\documentclass[10pt,letterpaper]{article}
\usepackage[left=1.03in,right=1.03in,top=.93in,bottom=.94in,headheight=14pt,headsep=15pt]{geometry}
\usepackage{amsmath,graphicx,booktabs,xcolor}
\definecolor{teal}{HTML}{006D68}
\definecolor{rust}{HTML}{B54922}
\definecolor{grid}{HTML}{CCD5D7}
\definecolor{tint}{HTML}{E6EFF2}
\definecolor{ink}{HTML}{172E38}
\usepackage[colorlinks=true,allcolors=teal,pdftitle={StrandLift: Real-Time Hair Simulation with Sparse Neural Prediction and Contact Correction}]{hyperref}
\newcommand{\topic}[1]{\par\medskip\noindent\textbf{#1.}\quad}
\newcommand{\mm}{\,\mathrm{mm}}
\newcommand{\model}{\textsc{StrandLift}}
\newcommand{\capline}[2]{\par\smallskip\noindent{\small\textbf{#1.} #2\par}\medskip}
\makeatletter
\@ifundefined{KV@Gin@alt}{\define@key{Gin}{alt}{}}{}
\long\def\@makecaption#1#2{\par\smallskip\noindent{\small\textbf{#1.} #2\par}}

\renewcommand{\section}{\@startsection{section}{1}{0pt}{-11pt}{5pt}{\large\bfseries}}
\renewcommand{\subsection}{\@startsection{subsection}{2}{0pt}{-8pt}{4pt}{\normalsize\bfseries}}
\renewcommand{\@maketitle}{\begin{center}
{\LARGE\bfseries\@title\par}\vspace{4pt}
\ifx\@author\@empty\else
{\large\@author\par}
\fi
{\small\url{https://github.com/mohebifar/strand-lift}\par}
\end{center}\vspace{3pt}}
\makeatother
\title{StrandLift: Real-Time Hair Simulation with Sparse Neural Prediction and Contact Correction}
\author{Mohamad Mohebifar}
\date{}
\ifdefined\pdfminorversion\pdfminorversion=7\fi
\begin{document}
\ifdefined\XeTeXversion\fi
\maketitle
\begin{figure}[!ht]
\centering
\includegraphics[width=\linewidth,alt={Four views of simulated hair during a rapid reversal, a forward tilt, recovery from a side rotation and laughter.}]{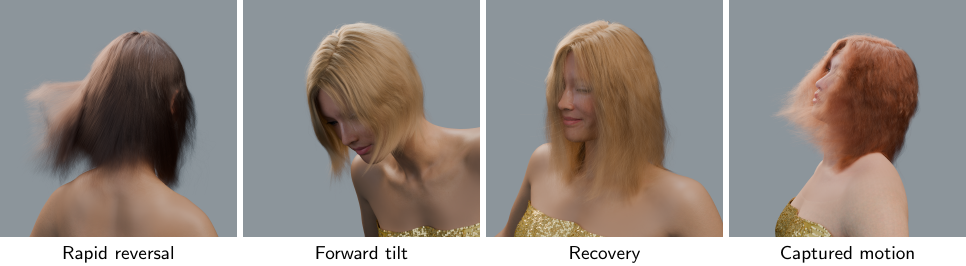}
\caption{Full-chain StrandLift with 120,000 strands. From left to right, long hair during a reversal (frame 49), a bob at $47^\circ$ of forward tilt (26), waves during recovery from a lateral rotation (135) and curls during captured laughter (95). The dress appears only in the renders.}
\end{figure}
\begin{abstract}
A hair simulator can predict motion at a few sites along each strand, but the curve reconstructed between sites can pass through the body. We study where to correct these contacts in StrandLift, a recurrent model with 18,608 parameters that predicts displacement residuals at eight sites on each of 120,000 strands.
On four development clips, one correction of the reconstructed output reduced the count of point samples more than 2 mm inside the body from 589,063 to 22,115. Correcting all 23 movable points during simulation left 1,529 such samples but reduced throughput from 1,091 to 619 updates/s.
On two rapid motions applied to two characters, adding a facial contact surface to both the eight-site update and the output reduced crossings deeper than 4 mm in a head-relative front region from 116,443 to zero. A separate rotation-dependent adjustment reduced mean position error against a rod simulation from 30.69 to 26.71 mm.
Combining the changes gave two such crossings and 26.80 mm error at 1,252 updates/s on an RTX 4090, including dense GPU output. Most of the improvement on high-acceleration frames occurred during running. Total hair travel fell from 87.0\% to 83.3\% of reference travel.
\end{abstract}

\section{Introduction}
In a video game, hair simulation shares a frame budget with character animation and rendering. Reducing the number of points updated per strand saves work but makes body contact harder to detect. As hair sweeps across a shoulder, contact can move between prediction sites. Even if the straight chord between two sites clears the shoulder, the reconstructed curve can intersect it (Fig.~2).

One way to reduce the cost of simulating dense hair is to animate a subset of guide strands and interpolate the motion of nearby hairs. The interpolated strands can penetrate the body \cite{guide}. A learned integrator shared across strands can instead advance each hair independently of a guide set \cite{neuroll}. This leaves a choice of where to spend computation along each strand.

In \model{}, a shared network predicts eight displacements per strand. We compare two ways to retain contact information. The full-chain solver interpolates the increments onto the current curve, corrects the curve and stores all link directions. A second solver advances eight chords and reconstructs the curve for output. A correction made only to that output disappears at the next step.

This distinction matters when the same part of a strand encounters the face on successive frames. We test whether a simple surface fitted to the head can prevent recurring crossings at the prediction sites. Separately, we vary the contribution of past displacement during rotation. Measuring both segment crossings and trajectory error reveals which change accounts for each improvement.
\newpage

\section{Related work}
\subsection{Physical hair models}
Inextensibility permits efficient position updates based on restoring link lengths \cite{ftl}. Discrete elastic rods also model bending and twisting, and a local--global GPU solver can resolve rod interactions with Coulomb friction \cite{admm}. Stable Cosserat Rods \cite{rod} applies a block descent formulation to the coupled position and orientation problem, building on vertex block descent \cite{vbd}. We use a separate implementation of this class of rod solver to generate trajectories for supervision and evaluation. The learned runtime does not advance material frames on the links.

Bulk hair motion admits a different approximation. McAdams et al.\ combine a continuum field with discrete self-contact to preserve volume and fine detail \cite{bulk}. The augmented mass--spring approach uses a ghost rest shape to preserve geometric features \cite{ams}. In our runtime, neighboring hairs exchange momentum through a shared grid. We retain the individual links for body interaction and approximate hair--hair contact through density and velocity coupling.

\subsection{Spatial reduction}
Guide-based simulation reconstructs dense hairs from other strands. Hsu et al.\ interpolate internal forces and regularize the resulting motion to limit drift and penetration \cite{guide}. Dynamic Gaussian Hair couples coarse-to-fine motion prediction to a representation of appearance \cite{dgh}. Our reduction takes place within a single strand. Both variants advance every strand, with a shared network predicting residuals at a subset of its points.

\begin{figure}[!ht]
\centering
\includegraphics[width=\linewidth,alt={Left: the straight chord clears the surface but the restored strand penetrates it. Right: correcting the interior points lifts the strand above the surface.}]{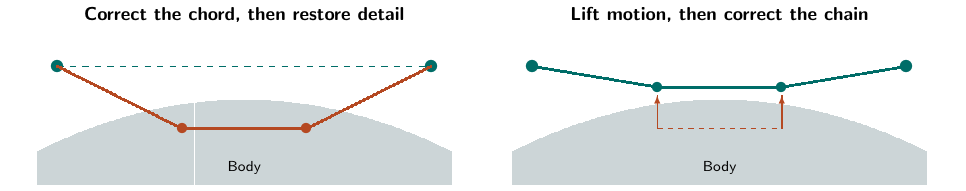}
\caption{A schematic contact at a curved span. On the left the chord clears the surface, but the restored curve intersects it. On the right the proposed motion reaches the interior points before correction. The sketch illustrates the order of operations, with no guarantee of intersection-free motion.}
\end{figure}

\subsection{Learned updates}
Quaffure predicts quasi-static hair drape \cite{quaff}. Neuralocks models dynamic motion \cite{locks}, and HairFormer combines a static model and a dynamic transformer \cite{former}. Neuroll learns a strandwise integrator in local coordinates with a learned body representation, stiffness conditioning and simulator-in-the-loop unrolling \cite{neuroll}. We train on stored rod trajectories and query local surface samples in a head-fixed frame. We approximate contact and reach at the prediction sites during training. At inference the variants differ in the geometry retained between frames.

NeDO learns an iterative optimizer for the incremental potential of cloth \cite{nedo}. Each learned step updates a numerical optimization state. Our predictor runs once per frame and estimates a displacement residual. The subsequent iterations solve geometric constraints without further network calls. We use independently trained weights.

Even with identical network weights, the two physical representations can produce different neural predictions after the first step. Each feeds its own corrected displacements into the next update. We therefore compare trajectories of the two complete systems.
\newpage

\section{StrandLift}
\subsection{State and prediction}
We work in a coordinate system attached to the head. Each strand has positions $\mathbf{x}_0,\ldots,\mathbf{x}_{24}$ in metres. Positions 0 and 1 fix the root and its direction. We denote the remaining indices by $\mathcal D=\{2,\ldots,24\}$ and the prediction sites by $\mathcal K=\{3,6,\ldots,24\}$. The time step is $h=1/30$ s. We initialize each trajectory from a settled pose $\mathbf e$ and clear the previous displacements and recurrent state.

At each site the network receives the rest position, the settled offset from rest, the displacement from the settled pose, the previous frame displacement and the inertial load. A surface query returns a gap $g$ and normal $\mathbf n$. We encode the query as $((1-d)\mathbf n,d)$ with $d=g/(12.5\mm)$. Four log-scaled material multipliers for bending, drag, damping and density radius complete the 156 input features. We set all four multipliers to one in the full-density comparisons.

The network concatenates these features with 20 recurrent values and applies two 64-unit layers with SiLU activations. Of the 48 linear outputs, 24 specify eight residual vectors, 20 update the recurrent values and four are padding. We clamp the recurrent values to $[-10,10]$. Including biases gives $177\cdot64+65\cdot64+65\cdot48=18{,}608$ trainable parameters.

Let $\mathbf v_i$ denote displacement over the preceding step and $\mathbf r_i$ the predicted residual. We use $B_\rho(\mathbf z)=\mathbf z\min(1,\rho/\|\mathbf z\|)$ with $B_\rho(\mathbf0)=\mathbf0$. For $i\in\mathcal K$,
\begin{equation}
 \mathbf d_i=B_{\rho_i}\!\left(\alpha\mathbf v_i+0.008\mathbf r_i-0.04(\mathbf x_i-\mathbf e_i)\right),
 \qquad \rho_i=\sqrt{\|\mathbf v_i\|^2+0.055^2}.
\end{equation}
The residual scale and the bound are in metres. The selected full-chain configuration uses $\alpha=0.850$. We describe this solver first and return to the reduced state in Sections~5 and~9.
\subsection{Full-chain lifting and interaction}
Set $\mathbf d_1=\mathbf v_1=\mathbf0$. For consecutive indices $a,b$ of $\{1\}\cup\mathcal K$, we interpolate increments by point index. For $a<i\le b$,
\begin{equation}
 (L\mathbf d)_i=\frac{(b-i)\mathbf d_a+(i-a)\mathbf d_b}{b-a},\qquad
 \mathbf p_i=\mathbf x_i+(L\mathbf d)_i+\beta h^2
 \mathbf f\!\left(\mathbf x_i,(L\mathbf v)_i/h\right).
\end{equation}
The operator acts on increments. Adding them to the current fine positions retains local curvature before projection. We deposit the movable points on an $80\times56\times64$ grid, smooth along each axis and compute $\mathbf f$ from excess density and velocity differences. The selected $\beta=0.42$ scales both pressure and drag.

\subsection{Contact and length projection}
We query the animated body field again at each proposed position. For an outward normal $\mathbf n$ and clearance $c$, the first correction adds $0.72\min(9\mm,\max(0,c-g))\mathbf n$. We then solve two linearized length problems. With constraint $C_i=\|\mathbf p_i-\mathbf p_{i-1}\|-\ell_i$, Jacobian $J$ and diagonal mobility $W$ equal to zero on pins and one elsewhere, each iteration applies
\begin{equation}
 (JWJ^\mathsf{T})\boldsymbol\lambda=-\mathbf C,\qquad
 \mathbf p\leftarrow\mathbf p+WJ^\mathsf{T}\boldsymbol\lambda .
\end{equation}
The matrix is tridiagonal because adjacent links share one point. A warp solves it by parallel cyclic reduction. We normalize the corrected edges to their stored lengths and recover positions by a prefix sum from the second pin.

If any movable point has gap below $\tau$, we push each such point toward $\tau+0.55\mm$ by at most 10 mm and repeat one length solve and normalization. We allow five passes with $c=3.25\mm$ and $\tau=2.65\mm$. The corrected site displacements enter the next frame. Length projection can reintroduce body intersections.

\topic{State between frames}The solver stores a direction for each of the 23 free links, but carries a displacement vector only at the eight sites. An interior contact can thus change the stored fine geometry even if neither neighboring site moves. At the next step the solver reconstructs the positions by summing the decoded edges and interpolates the site displacements anew. This representation discards independent velocity changes between sites.
\newpage
\section{Training and evaluation}
\subsection{Reference trajectories}
We generate reference hair motion with an offline Cosserat rod solver \cite{rod,vbd}. We use 80 substeps per frame, 256 iterations per substep and relaxation 1.3. The simulation includes moving body contact and volumetric interaction. We settle the hair for 15 stationary frames, retain the resulting configuration and clear the motion history. The neural solver receives these positions once. Each subsequent step uses its own corrected state and prescribed body motion.

The reference is a numerical trajectory. In a separate 3,000-strand check we doubled the substeps on four clips while preserving the initial state. For one cartwheel, 1.031\% of movable point samples changed by more than 10 mm. Doubling again from 160 to 320 reduced that fraction to 0.722\%. The selected model's mean errors against those three references were 43.28, 43.32 and 43.34 mm. These measurements address temporal refinement on the smaller case. They do not establish convergence at full density.

\subsection{Training on stored trajectories}
We fine-tune a recurrent model previously trained on multiple material settings. For fine-tuning we simulate 3,000 strands on eight training motions and two validation motions from subject 16 of the CMU database \cite{cmu}. Each motion appears with long straight, bob and curly hair. These repetitions give 1,638 training and 357 validation frames. The prediction horizons increase from 4 to 8, 16 and 24 frames. Each update samples 512 strand windows and starts the recurrent state at zero.

Training uses a cheaper approximation to the deployed step. We estimate the surface gap from the stored tangent plane at the reference point and the predicted offset. We push the site toward a 3.5 mm clearance and limit excessive separation of neighboring sites using the intervening arc length. A straight-through estimator passes gradients through the corrected prediction. During fine-tuning, the coefficient of the previous displacement is $\alpha=0.82$. The proxy omits the full-chain solve and shared volume grid.

Let $E$ be the position error at prediction sites in millimetres, $U$ the error in frame displacement and $S$ the difference in smoothed displacement magnitudes, using $\sqrt{\|\mathbf v\|^2+0.01}$. Let $P$ be the positive excess of predicted over reference penetration on the stored plane. We use the componentwise penalty $R(z)=\operatorname{mean}(\sqrt{1+z^2}-1)$. With $\Delta_s$ and $\Delta_t$ denoting first differences along the strand and in time, the loss is
\begin{align}
\mathcal L={}&1.50R(E)+0.65R(\Delta_s E)+0.15R(\Delta_s^2 E)+0.18R(E_{\rm tip}) \nonumber\\
 &+0.90R(U)+0.35R(\Delta_t U)+1.66R(S)+1.50R(\operatorname{mean}_t S)+0.45R(P).
\end{align}
We use mixed-precision AdamW with weight decay $10^{-4}$, gradient norm clipping at 1 and a cosine learning rate from $1.3\,10^{-4}$ to $1.5\,10^{-5}$. Fine-tuning uses 7,200 scheduled updates plus 16 warm-up updates. We select a checkpoint on 1,024 seeded validation windows of 32 frames. The reported run uses one seed (3215). Fine-tuning took 78.4 s, excluding the initial model and generation of reference trajectories.

\subsection{Measures}
We measure Euclidean position error in head coordinates at each frame, then average over all strands and all 25 points including both pins. Tip error uses the final point. For $N$ strands and $T$ steps, we measure the fraction of movable points below a signed distance threshold using a separate 2.5 mm body field $g_t$,
\begin{equation}
 P_\delta=\frac{100}{23NT}\sum_{t=1}^{T}\sum_{j=1}^{N}\sum_{i\in\mathcal D}
 {\bf1}\{g_t(\mathbf x_{tji})<-\delta\}.
\end{equation}
We report $P_0$ and $P_{2\mm}$ as percentages. The 2 mm threshold is smaller than a cell. We separately test line segments against body triangles in Section~\ref{sec:contact}.

\subsection{Code and model availability}
We fine-tuned the selected model on CMU motions (Section~4.2). For the \href{https://github.com/mohebifar/strand-lift/tree/f0be6052a6ff749fcd78a844ed4bd960e7d299de}{public release (\texttt{f0be605})}, we trained the same 18,608-parameter architecture from scratch on procedural characters, hair and motions. The repository includes the solver, training code and a separate benchmark. It excludes the checkpoints and character assets used in this study.

\newpage
\section{Spatial resolution and runtime}
\subsection{Chord and full-chain correction}
We fix the weights of an earlier 18,608-parameter predictor. The coarse solver advances eight chords from point 1 through the prediction sites. At readout it rotates each rest edge with its parent chord and sums the edges from the pin. The full solver corrects the fine positions in Eq.~(2). Both advance every strand with up to three contact repair passes.

The 5 mm body grid stores two consecutive poses and the 6.25 mm grid stores one. We average over a 45-frame run and a 34-frame turn for straight hair and the same turn for curly hair, weighting frames equally.

\capline{Table 1}{Matched spatial comparison at 120,000 strands. Grid spacing and mean error are in mm. Both contact columns are percentages of movable point samples. Rates exclude readout, including reconstruction of the chord geometry.}
\centerline{\small\begin{tabular}{@{}lllr rr rr@{}}
\toprule
Hair & Grid & Update & Error & $P_0$ & $P_{2\mm}$ & MiB & Updates/s\\
\midrule
Straight & 5.00 & Chord & 6.178 & 0.269 & 0.05453 & 59.11 & 982 \\
Straight & 5.00 & Full & 6.175 & 0.095 & 0.00269 & 57.55 & 625 \\
Straight & 6.25 & Chord & 6.166 & 0.288 & 0.05492 & 54.61 & 1008 \\
Straight & 6.25 & Full & 6.177 & 0.115 & 0.00304 & 52.99 & 687 \\
Curl & 5.00 & Chord & 7.010 & 1.464 & 0.57032 & 59.11 & 987 \\
Curl & 5.00 & Full & 7.068 & 0.106 & 0.00408 & 57.55 & 624 \\
Curl & 6.25 & Chord & 6.990 & 1.452 & 0.56347 & 54.61 & 1008 \\
Curl & 6.25 & Full & 7.047 & 0.130 & 0.00460 & 52.99 & 685 \\
\bottomrule
\end{tabular}}\medskip

With 5 mm cells, the full chain reduced the deep sample rate on the curly turn by a factor of 140, while its mean position error increased from 7.010 to 7.068 mm. At 6.25 mm the reduction was a factor of 122. On the 5 mm grid, throughput on the curly turn fell from 987 to 624 updates/s. Its lower memory use reflects the additional fine rest geometry that the chord implementation requires at readout.

\subsection{Runtime of the selected configuration}
We store each link length as a 16-bit integer in units of $0.5\,\mu\mathrm m$. We encode rest and current directions using two eight-bit octahedral coordinates each \cite{oct}. Settled offsets and previous displacements persist only at the eight sites. The recurrent state occupies 40 bytes per strand. We reuse the smoothed density workspace for batched inference after the force field is available. The FP16 network parameters occupy 36.34 KiB. Tracked simulation buffers total 52.99 MiB including weights, workspace, alignment and one streamed mesh. The measurement excludes the CUDA context, graph runtime, evaluation copies and renderer.

\capline{Table 2}{Development results at 120,000 strands. Columns 2--5 give mean position or tip errors in mm. Timings in ms include the moving field, network and corrections. The final row changes weights and runtime parameters relative to the first row.}
\centerline{\small\begin{tabular}{@{}lrrrrrr@{}}
\toprule
Configuration & Straight & Curly & All & Tip & Mean & P95\\\midrule
Initial & 6.098 & 7.374 & 6.736 & 16.38 & 1.486 & 1.574 \\
Fine-tuned & 6.095 & 6.615 & 6.355 & 15.04 & 1.554 & 1.675 \\
Fine-tuned + runtime selection & 5.924 & 6.365 & 6.145 & 14.55 & 1.488 & 1.581 \\
\bottomrule
\end{tabular}}\medskip

We evaluated 38 configurations on the run and turn with both grooms. This selection makes the 158 frames development data. With the original runtime settings, fine-tuning reduced curl error by 0.759 mm and straight error by 0.003 mm. The selected configuration changed $(\alpha,\beta,c,\tau)$ from $(0.852,0.18,3.8,3.2)$ to $(0.850,0.42,3.25,2.65)$ with distances in mm.

We timed CUDA graph updates on an RTX 4090 after a warm-up trajectory. We randomized method order per frame and synchronized after each step. Seven replays gave 1,106 measurements per configuration. The selected update averaged 1.488 ms, or 672 updates/s, with one measurement above 2 ms. The simulation advances by $1/30$ s per update. Timing excludes host transfer, initialization, readout, rendering and scoring.
\newpage
\section{Motion and body shape}
\subsection{Full-density stress cases}
We froze both configurations before evaluating six additional cases with 120,000 strands each. We retargeted the root and upper-body motion of a captured cartwheel and an eight-second laughter sequence from CMU \cite{cmu}. Scripted reversals reached $376^\circ$/s. Two scripted rotations reached $180^\circ$ of head tilt. Three shoulder variants share a single character, while the laughter sequence uses a second character. We checked mesh connectivity after correcting an open neck seam and regenerated all four affected cases.

\capline{Table 3}{Continuous rollouts at 30 Hz. Initial and Selected give mean position error in mm. Tip and Peak give the selected model's mean tip error and maximum frame-mean error in mm. Travel is total movable-point distance in head coordinates as a percentage of reference travel.}
\centerline{\small\begin{tabular}{@{}lrrrrrr@{}}
\toprule
Motion and hair & Steps & Initial & Selected & Tip & Peak & Travel (\%)\\\midrule
Cartwheel, straight & 60 & 42.61 & 44.74 & 106.03 & 77.80 & 92.0 \\
Broad shoulders, turns & 72 & 21.73 & 21.62 & 59.40 & 34.67 & 82.2 \\
Narrow shoulders, turns & 72 & 21.49 & 21.41 & 58.27 & 33.17 & 81.3 \\
Forward rotation, bob & 90 & 13.33 & 13.20 & 30.64 & 51.24 & 97.0 \\
Lateral rotation, waves & 150 & 30.14 & 31.53 & 76.75 & 68.71 & 135.4 \\
Laughter, curls & 240 & 13.94 & 13.50 & 31.10 & 35.05 & 101.6 \\
\bottomrule\end{tabular}}\medskip

The selected model reduced error in four cases, but the cartwheel and lateral rotation reversed the overall ranking. Initial and selected errors averaged 23.87 and 24.33 mm per case, or 21.54 and 21.84 mm per frame. Counting the two reversals as one motion gave 24.33 and 24.90 mm. We did not time these cases.

In a separate screen at 3,000 strands, we crossed ten recordings with two characters and two grooms. The selected configuration reduced mean error from 15.22 to 14.96 mm across 40 cases. The full-density tests reuse the cartwheel and part of the laughter recording from this screen. On the same straight cartwheel, the selected model averaged 44.95 mm at 3,000 strands and 44.74 mm at 120,000.

\begin{figure}[!ht]
\centering
\includegraphics[width=\linewidth,alt={The initial and selected models follow similar error trends. The selected model peaks at 68.71 mm during lateral rotation and 35.05 mm during laughter.}]{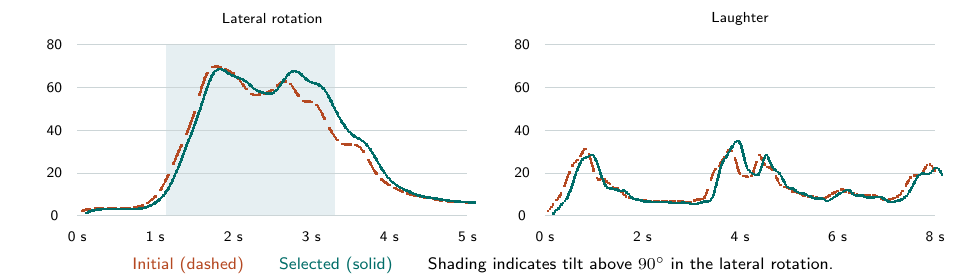}
\caption{Mean position error in mm at each step of two continuous trajectories. The traces overlap for much of each sequence. Both use the same vertical scale and start from their own settled reference state.}
\end{figure}

\subsection{Transient errors}
During the lateral rotation, the selected model's error peaked at 68.71 mm on frame 52. Mean error fell from 62.01 mm in the third second to 8.58 mm in the fifth. During the forward rotation it fell from a peak of 51.24 mm to a mean of 3.74 mm over the final half-second. In contrast, the cartwheel still averaged 50.45 mm over its last half-second. Recovery therefore depended on the motion and on the observation interval.

The selected model reproduced 81--82\% of reference travel on the reversals and 135\% on the lateral rotation. A single change to the velocity coefficient would have to address errors of opposite sign. Error did not grow monotonically over eight seconds of laughter. Stability over minutes remains untested.
\newpage
\section{Geometric diagnostics}
\begin{figure}[!ht]
\centering
\includegraphics[width=\linewidth,alt={Reference and StrandLift side by side for a reversal and an inversion. During inversion the simulated bundle is narrower than the reference.}]{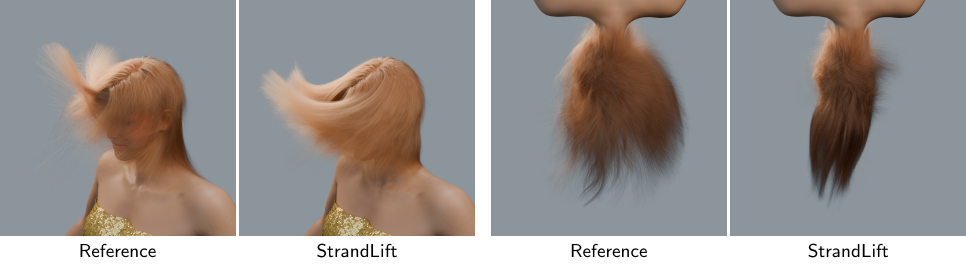}
\caption{Paired views at peak frame-mean error for the selected configuration. Left pair, frame 33 of the broad-shoulder reversal (34.67 mm). Right pair, frame 52 of the lateral rotation (68.71 mm). The inverted reference spreads laterally while the prediction forms a narrower bundle. We used identical cameras and lighting within each pair.}
\end{figure}

\subsection{Sensitivity to shoulder geometry}
The two reversal cases share the same rest curves and head transforms. At lateral distances of 170--190 mm from the head pivot, the upper shoulder surfaces differed in height by 54 mm. Yet the selected model's mean errors differed by only 0.21 mm. We therefore examined the response of corresponding points to the change in geometry.

For each movable point let $\Delta\mathbf x=\mathbf x_{\rm narrow}-\mathbf x_{\rm broad}$, with $\Delta\mathbf x^*$ defined analogously for the reference. The mean separation at initialization was 2.81 mm for both systems. Averaged over the motion, $\|\Delta\mathbf x^*\|$ was 5.16 mm and $\|\Delta\mathbf x\|$ was 3.04 mm. The mean vector discrepancy $\|\Delta\mathbf x-\Delta\mathbf x^*\|$ was 5.93 mm and reached 16.27 mm on average at the tips. The model was less sensitive to the shoulder edit on this motion. The comparison includes the effects of different initial drapes.

We also subtracted the initial separation vector for each point before measuring its change over time. The resulting mean magnitudes were 6.32 mm for the reference and 4.36 mm for the prediction. The smaller response persisted under this adjustment. This exploratory analysis concerns one paired motion, with three shoulder shapes in the full study derived from the same underlying mesh.

\subsection{Segment contact}\label{sec:contact}
We sampled 384 strands per case at five-frame intervals starting with frame 1. For each link we tested the segment against the animated triangle mesh and estimated signed depth at its free endpoint from the nearest surface normal. There were 1,218,816 link tests per method. Unlike the distance grid, these tests can detect an intersection even if both sampled endpoints lie outside.

\capline{Table 4}{Sampled mesh contacts. Deep means more than 2 mm inside. Outside counts link hits with two exterior endpoints. We exclude the first link from this last count because its pinned endpoint is unclassified. Maximum depth is in mm.}
\centerline{\small\begin{tabular}{@{}lrrrrr@{}}
\toprule Method & Inside points & Deep & Link hits & Outside & Max.\ depth\\\midrule
Reference & 228 & 8 & 1887 & 546 & 2.3 \\
Selected & 107 & 34 & 1871 & 480 & 33.7 \\
Initial & 118 & 26 & 1852 & 438 & 41.1 \\
\bottomrule\end{tabular}}\medskip

The selected configuration had fewer interior endpoints than the initial one (107 versus 118), but more endpoints deeper than 2 mm (34 versus 26). Segment hits increased from 1,852 to 1,871. Of the latter, 480 had two exterior endpoints. The reference itself produced 1,887 hits. Repeated hits can involve the same link, and near-tangent intersections and open edges at the lower mesh cutoff can affect the counts. We interpret these values as contact diagnostics. They do not measure the number of visible artifacts.
\newpage
\section{Output correction and learned motion}
\subsection{How much can a correction at readout recover?}
We revisited the comparison in Table~1. After rotating the rest edges to reconstruct the strand, we pushed each interior point along the runtime field normal by its depth plus 0.35 mm, capped at 10 mm. For affected strands we applied one linearized length solve and normalized the links. We tried one and three passes. We discarded the corrected output after each frame. Hashes of chord directions, velocities and recurrent state matched the unmodified solver at every step.

We repeated each timing seven times after warm-up, randomizing method order within each frame. These timings include the moving field and writing all three million positions to a common 68.66 MiB GPU buffer in double precision. The repair runs inside the reconstruction kernel. We excluded transfer to the host, scoring and rendering.

\capline{Table 5}{Curly turn, 5 mm runtime grid, 120,000 strands. Error is in mm. The three depth columns give percentages of all movable point samples from the 2.5 mm evaluation field. Hits count segment intersections on 768 sampled strands over all 34 frames. Rates include readout.}
\centerline{\small\begin{tabular}{@{}lrrrrrr@{}}
\toprule
Method & Error & $P_{1\mm}$ & $P_{2\mm}$ & $P_{4\mm}$ & Hits & Updates/s\\
\midrule
Chords & 7.010 & 0.93539 & 0.57032 & 0.17548 & 12,642 & 916\\
One pass & 6.996 & 0.05244 & 0.02010 & 0.00853 & 5,685 & 901\\
Three passes & 6.995 & 0.02398 & 0.00792 & 0.00366 & 4,835 & 884\\
Full chain & 7.068 & 0.01282 & 0.00408 & 0.00124 & 2,765 & 646\\
\bottomrule
\end{tabular}}\medskip

Each method used the same sampled strands for 600,576 segment tests against body triangles. The reference yielded 1,322 hits. The nearest-normal test of Section~\ref{sec:contact} found 3,592 endpoints deeper than 2 mm for chords, 196 after one pass, 97 after three passes and 23 for the full chain. Thus one pass left 4.9 times the full-chain rate on the field and 8.5 times the count on the sampled mesh. Sampling and the depth estimator both differ. Hits with two outside endpoints increased from 441 to 1,716 after one pass, even as total hits fell. Moving an endpoint outside can leave a segment crossing the body.

Of these 1,716 hits, 817 already crossed the mesh and 891 previously had an interior endpoint without a detected crossing. Only eight came from previously clear links. Sampling along each intersecting segment at intervals of at most 0.2 mm gave 566 hits deeper than 2 mm after one pass and 340 for the full chain. The ratio of total hit counts was 2.06 (95\% paired bootstrap interval 1.87--2.27, 5,000 resamples of entire strand histories). This interval describes sampling within one clip. It omits variation across motions and dependence among neighboring strands.

Across the three clips of Table~1, one pass reduced $P_{2\mm}$ from 0.20973\% to 0.01285\% at 5 mm and from 0.20794\% to 0.01362\% at 6.25 mm. The full chain yielded 0.00311\% and 0.00351\%, respectively. One-pass throughput on the 5 mm curly turn ranged from 747 to 976 updates/s across replays.

\subsection{How much motion comes from the network?}
We replaced the learned term $0.008\mathbf r_i$ in Eq.~(1) of the selected configuration with zero or with $0.6h^2 B_{35}(\mathbf a_i)$, where $\mathbf a_i$ is the change in inertial load relative to rest in $\mathrm{m/s^2}$. We retained the velocity and restoring terms, volume coupling and projections. Both controls omit inference. Setting the network's residual output weights and biases to zero independently reproduced every output position of the zero control.

\capline{Table 6}{Four development clips, 158 frames. Position errors are in mm. Free excludes the pins. Travel gives the total distance relative to the reference in percent. Rates include dense output.}
\centerline{\small\begin{tabular}{@{}lrrrrr@{}}
\toprule
Residual & All points & Free & Tip & Travel (\%) & Updates/s\\
\midrule
Zero & 24.325 & 26.441 & 64.071 & 1.6 & 974\\
Inertial & 22.156 & 24.083 & 47.452 & 86.9 & 859\\
Learned & 6.145 & 6.679 & 14.550 & 91.4 & 642\\
\bottomrule
\end{tabular}}\medskip

The inertial rule recovered much of the travel yet had higher position error than the learned residual on all four clips. These exploratory controls use two motions and two grooms. They do not compare against an independently tuned physical integrator.
\newpage
\section{Contact correction with eight simulated chords}
\subsection{Point and segment errors}
For the remaining comparisons we fix the selected weights of Table~2. The reduced solver stores eight chord directions, the site displacements and the recurrent state. The eight sites deposit mass and momentum and undergo contact and length projection. At readout we rotate fine rest edges through the shortest arc between the rest and current chord directions, then sum them from the second pin. We discard readout corrections after each frame.

With a 6.25 mm body grid we test five readout rules. Each active pass pushes points with gaps below 2.65 mm toward 3.20 mm, then restores lengths. The adaptive rule allows five passes for initial gaps below $-2\mm$, three for other penetrations and one otherwise, using the minimum gap per strand. A final variant also tests link midpoints and responds to the deepest incident sample for up to three passes.

\capline{Table 7}{Selected network, 158 frames. Error is in mm. Deep points count depths over 2 mm among 436,080,000 movable point samples in the evaluation field. Hits count mesh intersections among 2,790,912 link tests on 768 matched strands. Deep hits also exceed 2 mm along the link. Rates include dense output.}
\centerline{\small\begin{tabular}{@{}lrrrrr@{}}
\toprule
Method & Error & Deep points & Hits & Deep hits & Updates/s\\\midrule
Full chain & 6.145 & 1,529 & 3,760 & 264 & 619\\
Chords & 5.988 & 589,063 & 22,749 & 4,747 & 1,130\\
One pass & 5.987 & 22,115 & 5,667 & 779 & 1,091\\
Three passes & 6.000 & 6,391 & 4,431 & 495 & 1,013\\
Adaptive & 5.986 & 4,617 & 4,823 & 531 & 1,037\\
Midpoints & 6.059 & 9,697 & 3,912 & 362 & 853\\
\bottomrule
\end{tabular}}\medskip

All chord variants had lower mean error and more deep hits than the full chain. Adding midpoint tests to three passes reduced deep hits from 495 to 362 but increased deep point samples from 6,391 to 9,697.

\subsection{Local correction near the ears}
We then tested every movable link against the mesh. A deep hit requires an intersection and a sample deeper than the threshold. We sample both endpoints and intervals of at most 0.2 mm, assigning signs by the nearest triangle normal. This test misses buried links and crossings between frames.

Many running errors occurred near the ears. We compared a uniform 4.6 mm clearance threshold with a 3.8 mm threshold and a local quadratic surface on each side of the head. At readout we take the smaller of the body and lateral gaps. Both variants allow seven passes below $-1\mm$, three for other penetrations and one otherwise. Crossings deeper than 2 mm fell from 69,804 to 17,917, including a drop from 39,560 to 4,351 on the two runs. The full chain had 54,122 crossings but fewer deep field samples (1,529 versus 2,477).

We then fitted each patch to a neutral mesh of crown height $H$ above the head joint. We select $|x|>0.25H$, $|y|<0.24H$ and $0.046H<z<0.5H$. On each side we retain vertices within $0.075H$ of the outer extent. We take the median $y$ and midrange of the fifth and 95th height percentiles as $(y_c,z_c)$ and set the apex $a$ 2 mm inside that extent. In metres, the lateral gap is $|x|-a-0.10u+(9u^2+23v^2)/b$, with $u=z-z_c$, $v=y-y_c-0.19u$ and $b=H/0.176$. We apply the patch from point 7 onward for second pins above $0.078b$, with at most 4 mm of lateral correction per pass.

On the rapid motions of Section~10, fitting per head reduced crossings over 2 mm from 516,464 to 511,372 relative to the fixed surface. Crossings over 4 mm increased from 273,091 to 284,375. Many occurred in front of the head.

\subsection{Single-batch inference}
Reusing the dense output buffer for activations let us predict all 120,000 strands together instead of 9,472 at a time. Throughput rose from 967 to 1,258 updates/s with identical position hashes. Solver, staging and double-precision output used 54.60, 0.30 and 68.66 MiB, excluding driver, graph and renderer resources. Each step overwrites the prior output.
\newpage
\section{Facial contact and rapid motion}
\subsection{Motion pairs and parameter selection}
We applied a running change of direction with straight hair and a duck followed by a turn with curls to two characters, Studio and Seo. Each script drives the same head transforms on both characters for 42 steps at 30 Hz. Studio shares a character family with the training asset. Seo appeared in earlier evaluations. Each of the four trajectories starts from its own settled rod state. We retain the reference settings of Section~4, the moving body field, volume coupling and length projection. We use the automatically fitted ear surfaces and single-batch inference throughout.

We designate the 11 frames per clip with the largest magnitude of the second difference of head position as rapid frames. This measure describes translational acceleration. The control signal for the solver, defined below, measures the effects of rotation. They need not peak on the same frames.

We evaluated 105 settings including repeats on Studio, with the network weights fixed. In a final grid of 27 settings, we minimized the mean of four errors, giving equal weight to the full sequence and rapid subset of each Studio clip. We then froze the five variants in Table~8 before evaluating their changes on Seo. We already knew the ear baseline on both characters. The comparison on Seo tests transfer of the selected settings to another mesh under the same two scripts. Hair style and script vary together.

\subsection{A fitted surface in the simulated state}
The ear surfaces only affect readout. For the face we can also constrain the seven outer prediction sites before and during length repair, so their corrected displacements affect subsequent steps. At readout the face test starts at point 4. We keep the animated mesh in both variants and approximate the front of the face with an ellipsoid in head coordinates.

With distances in mm, we set the center to $\mathbf c=(0,-36,44)$ and the radii to $\mathbf a=0.97(78,D-36,116)$. Here $D$ is the largest $-y$ among neutral vertices with $|x|<22$ and $4<z<67$. Only the front-to-back radius varies by character. For $F(\mathbf x)=\|(\mathbf x-\mathbf c)\oslash\mathbf a\|-1$, where $\oslash$ denotes componentwise division, we estimate the gap by $F/\|\nabla F\|$. Within $|x|<96$, $y<-24$ and $-95<z<165$, we use this gap and its outward normal if the gap is below both 6 mm and the body field gap. This smooth approximation can push hair away from regions of concave skin.

\subsection{Response to head rotation}
The head-frame inertial map is affine in position and velocity. Let $A$ and $V$ be its position and velocity blocks after averaging the map over ten motion samples in a step. We set $s=\min(1,\max(0,(\|A\|_F-20)/24))$, using $\mathrm{s}^{-2}$ for the entries of $A$. We replace the displacement in Eq.~(1) by
\begin{align}
\mathbf d_i=B_{\rho_i}\bigl(& (0.85-0.11s)\mathbf v_i
 +(1+0.15s)\bigl[0.008\mathbf r_i-0.04(\mathbf x_i-\mathbf e_i)\bigr] \nonumber\\
 &+0.80s h^2 B_{30}\bigl(V(0.1\mathbf v_i)\bigr)\bigr).
\end{align}
The last term uses a scaled velocity estimate $0.1\,\mathrm{s}^{-1}\mathbf v_i$ and caps its acceleration contribution before weighting at $30\,\mathrm{m/s^2}$. The map includes damping. This empirical rule changes the contribution of prior motion, the network and the restoring force together.

\subsection{Contact measure}
We test all 463,680,000 moving link and frame pairs per variant against the original body triangles. We call an intersecting link severe when its sampled depth exceeds 4 mm. The front region includes links whose midpoint satisfies $|x|<85$, $y\leq-60$ and $-50<z<125$ in head-local mm. A persistent crossing can count in many frames. This region can also contain parts of the torso.

On 1,536 matched strands we independently repeated the test in Blender. Per-frame intersection counts matched the GPU audit. For the baseline, Blender found 1,472 severe front crossings and the GPU found 1,474. Both found zero for the combined method in this subset.

\topic{Timing protocol}We timed synchronized CUDA graphs on an RTX 4090 after two warm-up replays. Ten continuous replays randomized method order within each frame. Each step includes GPU input staging, field construction, volume interaction, inference, constraint solves and writing three million double-precision positions to GPU memory. We exclude setup, host readback, scoring and rendering.
\newpage
\section{Results on rapid motions}
\capline{Table 8}{Two motions, two characters and 120,000 strands. Mean and Rapid give errors in mm over 168 and 44 frames. Front is a subset of Body. Both count crossings deeper than 4 mm. All rows use the same weights, mesh field and ear surfaces.}
\centerline{\small\begin{tabular}{@{}lrrrrr@{}}
\toprule
Correction & Mean & Rapid & Front & Body & Updates/s\\\midrule
Ear baseline & 30.689 & 31.70 & 116,443 & 284,375 & 1,331\\
Face at readout & 30.706 & 31.71 & 18,014 & 45,950 & 1,276\\
Face in state and at readout & 30.845 & 31.88 & 0 & 17,377 & 1,303\\
Motion only & 26.706 & 28.45 & 97,493 & 202,636 & 1,331\\
Face and motion & 26.802 & 28.54 & 2 & 21,382 & 1,252\\
\bottomrule
\end{tabular}}\medskip

Adding the face surface at readout left 18,014 severe front crossings. Extending it to the simulated state removed all of them. The rotation rule alone reduced mean error by 3.98 mm. Together the changes reduced mean error by 12.7\% and severe body crossings by 92.5\%. Both remaining front crossings occurred in the Studio run at frame 17 (4.34 and 6.94 mm).

\capline{Table 9}{Ear baseline and combined method by clip. Units follow Table~8. We selected settings on Studio.}
\centerline{\small\begin{tabular}{@{}lrrrrrr@{}}
\toprule
&\multicolumn{2}{c}{Mean}&\multicolumn{2}{c}{Rapid}&\multicolumn{2}{c}{Front}\\
\cmidrule(lr){2-3}\cmidrule(lr){4-5}\cmidrule(l){6-7}
Character and motion & Base & Both & Base & Both & Base & Both\\\midrule
Studio, cut & 36.90 & 31.24 & 38.33 & 32.18 & 34,934 & 2\\
Seo, cut & 35.59 & 29.59 & 36.42 & 29.96 & 24,293 & 0\\
Studio, duck & 25.06 & 22.95 & 25.73 & 25.64 & 33,328 & 0\\
Seo, duck & 25.21 & 23.42 & 26.31 & 26.39 & 23,888 & 0\\
\bottomrule
\end{tabular}}
\begin{figure}[!ht]
\centering
\includegraphics[width=\linewidth,alt={Framewise error reductions for Studio and Seo. Both running clips show large gains and brief losses. Changes during ducking and turning are smaller.}]{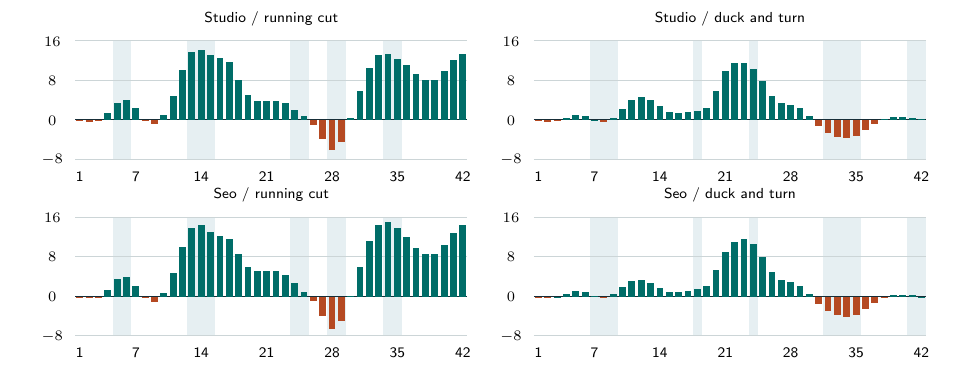}
\caption{Baseline minus combined error in mm at each frame. Negative bars indicate worse performance. Shading marks the 11 highest-acceleration frames per clip.}
\end{figure}

Most rapid-frame gains came from running. During the ducks, gains near frame 23 gave way to losses on four rapid frames (Fig.~5). Mean rapid-frame error for the ducks barely changed (26.022 to 26.015 mm). On Seo, mean error over both full clips fell from 30.40 to 26.51 mm.

\topic{Implications for games}The combined method averaged 0.799 ms per update (95th percentile 0.868 ms). All 1,680 steps finished within 1 ms. For scale, a game displaying 60 frames/s has 16.67 ms per frame. Our integrator advances $1/30$ s per step. A game could interpolate between updates, but we have not measured contact during interpolation or GPU contention with rendering.
\newpage
\section{Discussion and conclusion}
Correcting only the reconstructed output removed most deep point penetrations. Full-chain projection left fewer deep segment crossings (Tables~5 and~7), though the solvers also differ in deposition and reconstruction. Within the eight-chord solver, extending facial correction from readout to the simulated state reduced severe front crossings from 18,014 to zero (Table~8).

The rotation adjustment accounted for most of the gain in position accuracy. With both changes, travel fell from 87.0\% to 83.3\% of reference travel and maximum body penetration at a crossing rose from 19.59 to 21.96 mm. In the independent sample, front-region points within 5 mm outside the skin fell from 119,963 to 65,844 (reference 85,772). This may reflect excess clearance, although different numbers of points enter the region.

\topic{Where the front region fails}During a recorded soccer kick (CMU 10\_01), severe front crossings fell from 1,544 to 1,001. We mapped each first intersection back to the neutral mesh using barycentric coordinates. Of the baseline hits, 994 mapped more than 60 mm below the head joint, as did all 1,001 remaining hits. The moving box thus included body crossings below the head. Mean error rose from 7.991 to 7.994 mm on the kick and from 5.762 to 5.784 mm on a separate straight run. Table~8 excludes both clips.

Neuroll reports 6.503 ms at 120,000 strands on an RTX 4080 Laptop GPU, with its quantitative motion comparison at 3,000 strands over 2,000 frames \cite{neuroll}. Our timings use an RTX 4090 and short clips. Differences in hardware, reference trajectories and timing scope preclude a speed or accuracy ranking.

Few characters and motions were tested. We omit independent hand, garment and ground contacts and pairwise strand friction. We did not test the fast variant on the inversions of Table~3. Agreement with the rods measures numerical error and cannot establish perceptual equivalence.

\topic{Rendering and acknowledgments}We rendered MetaHuman characters in Blender Cycles at $1536\times1536$ pixels and 2,048 samples per pixel with Open Image Denoise. We disabled motion blur and depth of field. Newton draped the dress separately on each static pose. The dress had no effect on hair contact. The CMU Graphics Lab Motion Capture Database received NSF support under EIA-0196217 \cite{cmu}.

{\footnotesize\noindent StrandLift uses Unreal\textregistered{} Engine. Unreal\textregistered{} is a trademark or registered trademark of Epic Games, Inc. in the United States of America and elsewhere. Unreal\textregistered{} Engine, Copyright 1998 -- 2026, Epic Games, Inc. All rights reserved.\par}

\end{document}